\documentclass[aps,twocolumn,superscriptaddress,floatfix,nofootinbib,raggedbottom]{revtex4-2}

\usepackage[T1]{fontenc}
\usepackage[utf8]{inputenc}
\usepackage{amsmath,amssymb,amsfonts}
\usepackage{bm}
\usepackage{braket}
\usepackage{booktabs}
\usepackage{graphicx}
\usepackage[dvipsnames]{xcolor}
\usepackage[colorlinks=true,linkcolor=NavyBlue,citecolor=NavyBlue,urlcolor=NavyBlue]{hyperref}
\usepackage{orcidlink}
\usepackage{enumitem}
\usepackage{xspace}

\newcommand{\MITBIH}{MIT-BIH\xspace}
\newcommand{\PTBXL}{PTB-XL\xspace}
\newcommand{\AUROC}{AUC\xspace}

\begin{document}

\title{{Does Quantum Advantage Survive Classical Baseline Tuning? ECG and Collider Anomaly Detection}}

\author{Georgios Kritopoulos\orcidlink{0009-0004-6436-4302}}
\altaffiliation[Present address: ]{TUM School of Computation, Information and Technology, Technical University of Munich, 80333 Garching, Germany}
\affiliation{Department of Physics, University of Crete, Heraklion 71003, Greece}

\author{Georgios Neofotistos\orcidlink{0000-0001-5929-7337}}
\email[Corresponding author: ]{neofotistos@physics.uoc.gr}
\affiliation{Department of Physics, University of Crete, Heraklion 71003, Greece}
\affiliation{John A. Paulson School of Engineering and Applied Sciences, Harvard University, Cambridge, MA 02138, USA}
\affiliation{Faculty of Energy Engineering, Tashkent University of Technology, 100095 Tashkent, Uzbekistan}

\author{Georgios D. Barmparis\orcidlink{0000-0002-5906-9868}}
\affiliation{Department of Physics, University of Crete, Heraklion 71003, Greece}
\affiliation{Institute of Electronic Structure and Laser (IESL), Foundation for Research and Technology Hellas (FORTH), 71110 Heraklion, Greece}

\author{Giorgos P. Tsironis\orcidlink{0000-0003-4793-0224}}
\affiliation{Department of Physics, University of Crete, Heraklion 71003, Greece}
\affiliation{John A. Paulson School of Engineering and Applied Sciences, Harvard University, Cambridge, MA 02138, USA}
\affiliation{Faculty of Energy Engineering, Tashkent University of Technology, 100095 Tashkent, Uzbekistan}
\affiliation{Institute of Electronic Structure and Laser (IESL), Foundation for Research and Technology Hellas (FORTH), 71110 Heraklion, Greece}

\date{November 6, 2026}

\begin{abstract}
Quantum kernels are sometimes reported to outperform classical methods, but some comparisons rely on untuned classical baselines or random data splits. We test this claim on ECG {and Collider} anomaly detection. A convolutional autoencoder compresses each heartbeat into a latent vector, an eight-qubit feature map embeds it, and the resulting fidelity kernel is used in a one-class support vector machine trained on normal beats only. We use the MIT-BIH and PTB-XL databases with patient-disjoint training, validation and test sets. The hyperparameters of every detector are chosen on the validation patients, using their labelled anomalies. Following the default setting of the released code of Belis et al., the test patients are then scored once, after an earlier exploratory run, on a balanced sample of 720 events in five folds, for {five repeats with different random-number-generator (RNG) seeds}. On MIT-BIH the best quantum kernel reaches an AUC of 0.821 (95\% CI 0.728 to 0.898). This is not distinguishable from the best-tuned classical kernel (difference $-0.003$, CI $-0.038$ to $0.034$). We detect no effect of entangling gates on either dataset, although the intervals allow effects of up to about 0.05. On PTB-XL the quantum kernel beats an untuned RBF kernel by 0.083, but not a tuned one, and it stays below an RBF trained on all data ($-0.050$). On PTB-XL the apparent advantage therefore depends on how carefully the classical baseline is tuned. The reconstruction error of the autoencoder alone has the highest AUC on MIT-BIH (0.872). {A reassessment of the original LHC benchmark reproduces its reported quantum--default-RBF gap, but finds that it does not persist in AUC against a validation-tuned classical RBF and Laplacian kernels in the examined settings.}
\end{abstract}


\maketitle

\section{Introduction}
\label{sec:intro}

Quantum kernel methods map data into the state space of a quantum circuit and use the overlap of two states as a similarity measure \cite{havlicek2019,schuld2019}. The circuits can be shallow enough for noisy intermediate-scale devices \cite{preskill2018}. Whether the resulting kernels help on real data is still open, and the answer seems to depend on the data, the encoding and the circuit \cite{thanasilp2022,kubler2021,huang2021}. A large benchmark of quantum classifiers found that classical models usually won, and that removing entanglement often did not hurt \cite{bowles2024}. The same study stresses that conclusions depend strongly on how the hyperparameters are searched. Machine-learning methods have also been applied to quantum error-correcting codes and energy transfer \cite{chalkiadakis2023,andronis2023}.

Arrhythmias are common, with atrial fibrillation and flutter alone affecting about 53 million people in 2021 \cite{cheng2024}. Our method scores single beats, so it targets events such as ectopic beats more than rhythm disorders. ECG anomaly detection is a convenient test case. Only normal beats are needed for training, which fits settings where labelled arrhythmic examples are scarce, and autoencoders are a common tool for this task \cite{shan2022,lomoio2025}, as is ECG-based machine learning for other clinical questions \cite{angelaki2021,angelaki2025}. Mechanistic models of the ECG, such as the T-wave inversion in a cardiac model \cite{angelaki2024}, offer a complementary route. Quantum methods have been applied to ECG data before \cite{ozpolat2023,kritopoulos2026}, as well as to other clinical prediction tasks \cite{tampakaki2026}. The closest prior work, a quantum-inspired angle-distance kernel for ECG classification and one-class detection \cite{salehi2026}, already uses strict patient-wise splits. Its kernel, however, is built from eight hand-crafted features and a simulated quantum coding scheme, and it does not vary entangling gates. To our knowledge, the effect of entangling gates in a circuit-defined kernel has not been studied under a patient-level evaluation. This matters because splits that put beats of the same patient in both training and test sets can reward memorization of patient-specific morphology, which the inter-patient partition of de Chazal et al. \cite{dechazal2004} avoids.

{Our ECG analysis is inspired by the quantum feature-map design of Belis et al. \cite{belis2024}, originally developed for LHC collision events; our patient-disjoint splits, validation procedure and ECG anomaly-detection protocol are defined independently.} 
Belis et al. \cite{belis2024} reported substantial improvements of quantum over classical kernel methods in anomaly detection of high-energy collision events. {Their study compared several classical kernel families and examined values of the one-class SVM parameter $\nu$. However, the released RBF reference implementation retains the default kernel bandwidth $\gamma$, without an explicit bandwidth search reported for that baseline.} This raises the question of whether an apparent quantum advantage may depend on the optimization of the classical reference model. We investigate this issue in a different physical setting, {using a 600-beat kernel-training budget and a balanced 720-beat ECG test sample while selecting quantum and classical hyperparameters on patient-disjoint validation data. The 720-event setting comes from a default in the released code, not from the main $10^5$-event evaluation reported in the HEP article.}
{We additionally revisit the original LHC dataset, reproducing the published comparison and evaluating the effect of validation-based tuning of the classical kernel (RBF and Laplacian).}
The design choices follow from the concerns above. All splits are patient-disjoint. All models, quantum and classical, are tuned on the same validation patients.  Our contributions are:
\begin{enumerate}[leftmargin=1.3em,itemsep=0pt]
\item a fidelity-kernel one-class SVM for ECG anomaly detection on two databases, with the exact statevector kernel of Qiskit.
\item a controlled comparison of product-state, linear-chain and all-to-all feature maps against tuned classical kernels, isolation forest, local outlier factor and reconstruction error.
\item a statistical protocol with fold-wise scores, patient-level bootstrap intervals, {five repeats with different random-number-generator (RNG) seeds} and multiple-comparison correction.
{\item a direct reassessment of the published HEP benchmark, separating reproducibility of the original result from sensitivity to classical kernel tuning.}
\end{enumerate}

\section{Methods}
\label{sec:methods}

\subsection{Data and splits}
\label{sec:data}

\MITBIH \cite{moody2001,goldberger2000} has 48 half-hour recordings at 360~Hz. We use lead MLII, normalize each record by its mean and standard deviation, and cut a window of 360 samples (1~s) around every annotated beat. This is longer than the 187-sample windows of the public beat dataset derived from Kachuee et al. \cite{kachuee2018} and includes the P wave. The four paced records (102, 104, 107, 217) are excluded following AAMI EC57 \cite{aami2012}. Only genuine beat classes are used. AAMI class N (normal, with the symbols N, L, R, e and j) is the normal class, and classes S (supraventricular), V (ventricular) and F (fusion) are anomalies. Class Q and all annotations that are not beats, such as rhythm changes and signal-quality markers, are removed. 
We use the inter-patient DS1/DS2 partition of de Chazal et al. \cite{dechazal2004}. Record 202 comes from the same subject as record 201, which is in DS1, so we remove it from the test set. DS2 then gives 21 test records. DS1 is split by record into 16 training and 6 validation records (106, 118, 119, 201, 203, 215). The validation records were drawn at random with a fixed seed, and the draw was repeated until they held at least 50 beats each of classes S and V. Training uses 33{,}271 normal beats. The validation set has 14{,}589 beats (2{,}019 anomalous) and the test set 47{,}545 beats (5{,}370 anomalous, 11.3\%).

\PTBXL \cite{wagner2020} has 21{,}837 twelve-lead recordings from 18{,}885 patients, of which 21{,}799 recordings from 18{,}869 patients are used here. Signals are normalized per lead, resampled from 500 to 360~Hz, and R-peaks are found with the XQRS detector of \texttt{wfdb} \cite{wfdb2023} on lead II. Windows of 360 samples are cut from all 12 leads. A recording is normal if its NORM likelihood is at least 80\%, and every beat inherits the label of its recording. The official folds are patient-disjoint. Folds 1 to 8 are used for training (75{,}851 normal beats), fold 9 for validation (24{,}684 beats) and fold 10 for testing (24{,}812 beats from 2{,}198 recordings, 61.8\% anomalous).

\subsection{Test sample}
\label{sec:sample}

{For the ECG experiments we use the default 720-event, five-fold testing option in the released code of Belis et al. \cite{belis2024,belis2023code}. This is not the test-set size used for the principal HEP results of their publication, which evaluated approximately $10^5$ events.} One sample of 720 events, 360 normal and 360 anomalous, is drawn once at random from the test patients (seed 42) and kept identical for every model and every autoencoder seed. The sample is drawn using the test labels, which fixes the prevalence at 50\%, and it is cut into five random folds of 144 events that mix events of the same record. {We use AUC to denote the area under the receiver operating characteristic (ROC) curve throughout.} We report the \AUROC of the full sample, which differs from the mean of the five fold values by at most 0.0003, together with the standard deviation of the fold \AUROC. On \MITBIH it contains events from all 21 test records, with 131 S, 207 V and 22 F beats among the anomalies. On \PTBXL it contains events from 585 patients. Because the sample is balanced, a precision-recall curve would refer to a prevalence of 50\% and is not used. An earlier run of the same pipeline scored every test beat, with independently trained autoencoders. It gave the same conclusions. The best quantum kernel minus the best classical kernel was $-0.015$ (CI $-0.048$ to $0.013$) on \MITBIH and $-0.016$ (CI $-0.047$ to $0.010$) on \PTBXL.

\subsection{Autoencoder}
\label{sec:ae}

A one-dimensional convolutional autoencoder maps each beat to a latent vector $\mathbf{z}\in\mathbb{R}^8$. It has three strided convolutional layers, two fully connected layers at the bottleneck, and a mirrored decoder. It is trained on normal beats of the training patients with mean squared error and the Adam optimizer \cite{kingma2015} in PyTorch \cite{paszke2019}. Early stopping uses the reconstruction error of normal validation beats, and the weights of the best validation epoch are kept. {Although the autoencoder is trained for dimensionality reduction, its per-beat reconstruction error can independently serve as an anomaly score: unusually poorly reconstructed beats are ranked as more anomalous \cite{sakurada2014}. This is the ``Autoencoder (reconstruction error)'' reference detector in Table~\ref{tab:main}.} Autoencoders are also used to compress the states of chaotic systems \cite{almazova2021}, and Ref.~\cite{tsironis2025} gives an introduction to such models.

\subsection{Quantum kernel}
\label{sec:kernel}

\begin{figure}[t]
\centering
\includegraphics[width=0.95\columnwidth]{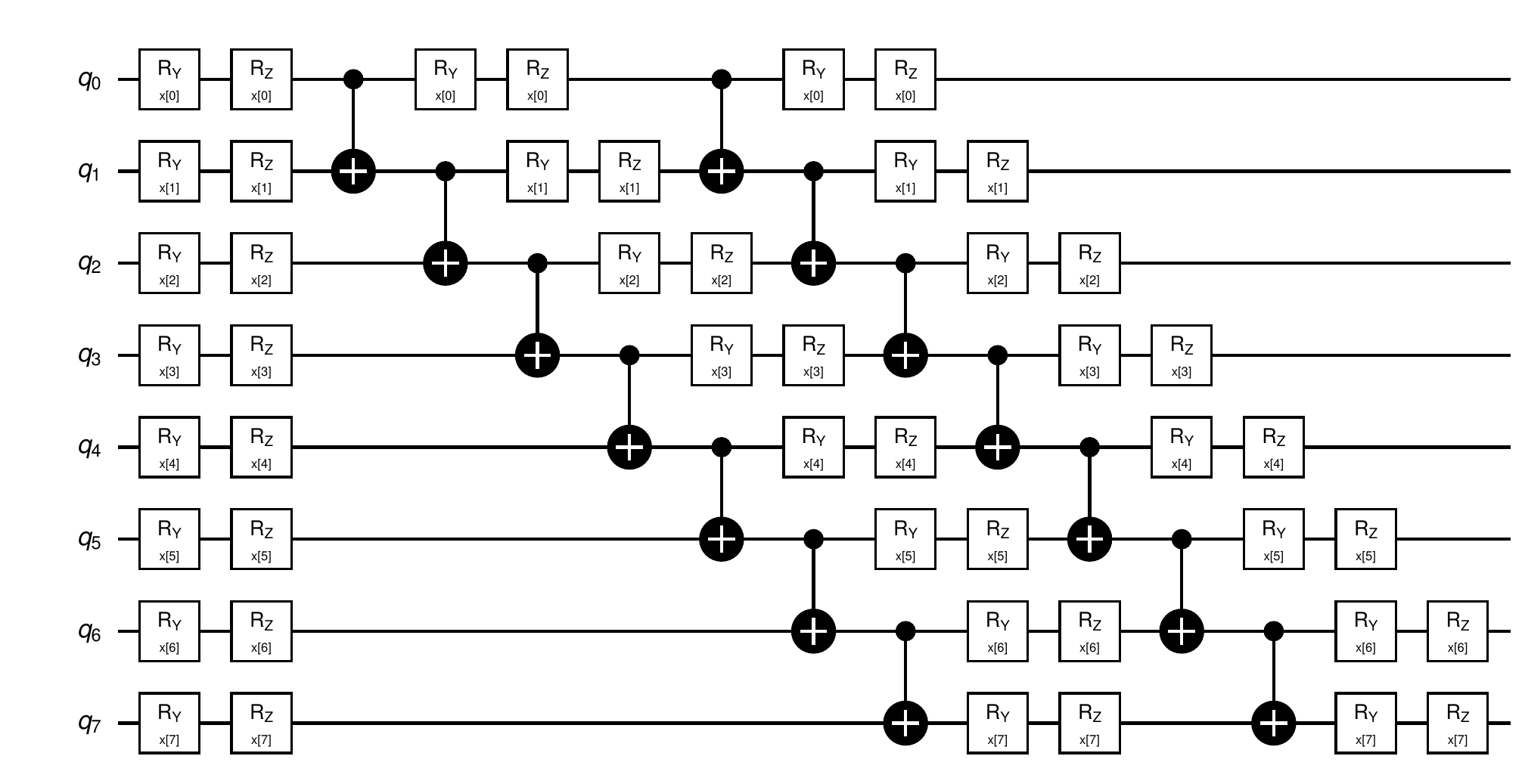}
\caption{Feature map of the linear chain with $L=3$ on eight qubits. Each layer applies $R_y(\theta_i)$ and $R_z(\theta_i)$ to qubit $i$, and a chain of CNOT gates sits between layers. The product-state map has the same rotations without the CNOT gates.}
\label{fig:circuit}
\end{figure}

Each latent coordinate is scaled to a rotation angle,
\begin{equation}
  \theta_i = c\,\pi\,\frac{z_i-m_i}{M_i-m_i},
  \label{eq:angles}
\end{equation}
where $m_i$ and $M_i$ are the minimum and maximum of coordinate $i$ over the 600 training beats used to fit the classifier. The same values are applied to validation and test beats without clipping. The range factor $c\in\{0.25,0.5,1,2\}$ acts as a kernel bandwidth \cite{shaydulin2022} and is chosen on validation data. Qubit $i$ receives $R_y(\theta_i)$ followed by $R_z(\theta_i)$, and an entangling block $W$ is placed between layers, with the same angles re-uploaded in every layer \cite{perez2020}:
\begin{equation}
  U(\boldsymbol{\theta}) = G(\boldsymbol{\theta})\,\bigl[W\,G(\boldsymbol{\theta})\bigr]^{L-1},
  \quad G=\bigotimes_{i=1}^{8}R_z(\theta_i)R_y(\theta_i)
  \label{eq:circuit}
\end{equation}
We compare three topologies for $W$ (Fig.~\ref{fig:circuit}): none (product state), a linear chain of seven CNOT gates between neighbouring qubits, and all-to-all connectivity with 28 CNOT gates. A final block would cancel in the kernel, so at $L=1$ all topologies give the same product-state kernel. Entangling circuits are therefore compared for $L\in\{2,3,4\}$ and the product state for $L\in\{1,\dots,4\}$. The kernel is
\begin{equation}
  k(\mathbf{z},\mathbf{z}')=\bigl|\braket{0|U^\dagger(\boldsymbol{\theta})\,U(\boldsymbol{\theta}')|0}\bigr|^{2}
  \label{eq:kernel}
\end{equation}

The kernel is computed exactly, without shot noise, with the \texttt{FidelityStatevectorKernel} of Qiskit Machine Learning \cite{qiskitml2024,qiskit2024}. With only 720 test events the stock implementation is fast enough, so no custom code is involved. In our tests it agrees with an independent simulation and with the circuit code of Belis et al. A one-class SVM \cite{scholkopf2001} is trained on a precomputed kernel of 600 normal training beats, following Belis et al. \cite{belis2024}. The anomaly score is the negative of the one-class SVM score. In their released code \cite{belis2023code} the classical baseline is an RBF one-class SVM with the scikit-learn default \texttt{scale} kernel width, which motivates the tuned baselines below.

\subsection{Baselines and model selection}
\label{sec:baselines}

Classical one-class SVMs use the RBF, Laplacian, polynomial, cosine and rational-quadratic kernels of scikit-learn, with grids over their parameters and over $\nu$, on latents standardized with the same 600 beats. We also fit an isolation forest \cite{liu2008} and a local outlier factor \cite{breunig2000}, both at 600 beats and with all training data, with much smaller grids (2 and 5 settings), and an RBF SVM tuned on all training data. The ``best classical kernel'' is the one with the highest validation \AUROC among all one-class SVM kernels. An untuned RBF SVM, with the scikit-learn default \texttt{scale} kernel width, $\nu=0.1$ and latents scaled to $[0,\pi]$ \cite{pedregosa2011}, is listed as a reference. We used Qiskit 2.4.1, Qiskit Machine Learning 0.9.0, scikit-learn 1.7.2, PyTorch 2.11 and wfdb 4.3.1.

The classical grid has 42 kernels, 14 RBF and 14 Laplacian widths from $2^{-10}/d$ to $8/d$ (with $d$ the latent dimension), 4 polynomial, 1 cosine and 9 rational-quadratic settings, each combined with 9 values of $\nu$ (378 configurations). The quantum grid covers topology, depth, angle range and $\nu$ (360 configurations). The 600 training beats are drawn at random from the normal training beats, once per seed. Validation \AUROC uses the labelled anomalies of the validation patients (all 14{,}589 beats on \MITBIH and 24{,}684 on \PTBXL), so the detectors are unsupervised in training and supervised in model selection. For every model family, the configuration with the highest validation \AUROC is locked and scored once on the test patients. The best quantum kernel (``Q-best'') is the best configuration over all topologies, including the product state. Operating thresholds are also fixed on validation data. Test labels are used to draw the balanced sample and to score the models, and they play no role in any choice. The autoencoder architecture, its training settings and the grid ranges were fixed before the final run, after an earlier exploratory run. The 600-beat budget applies to the kernel stage only, because the autoencoder is trained on all normal training beats, which gives the reconstruction-error baseline more data.

\subsection{Statistics}
\label{sec:stats}

The whole pipeline, from autoencoder training to testing, is {run five times with different RNG seeds}. We report the test \AUROC of the 720-event sample, averaged over seeds, together with the standard deviation over the five folds. Events of one record are correlated, so confidence intervals come from a two-level bootstrap \cite{efron1993} with 10{,}000 replicates. Each replicate draws whole records (or patients on \PTBXL) of the sample and, independently, the five RNG seeds with replacement. Paired comparisons use the same draw for both models. We give percentile intervals and two-sided bootstrap $p$ values, adjusted by the Holm method \cite{holm1979} within families of comparisons specified before the final run: topology (3 tests), best quantum versus best classical (1), best quantum versus each matched-budget model (6), and best quantum versus all-data models and reconstruction error (4). The training-size analysis forms further families of its own. There is no correction across families or datasets. The intervals condition on the fixed 720-event sample, the training patients and the validation patients, and they do not cover the choice among the hundreds of configurations. With 21 test records the intervals on \MITBIH are wide, and we read a difference whose interval includes zero as not detected, not as absent.

As a sensitivity analysis, the training size $N$ is varied over $\{100, 300, 600, 1200, 1800\}$ on nested training sets. At every $N$, depth, angle range, $\nu$ and the classical kernel parameters are selected again on validation data. The value $N=600$ remains the primary result, and no best $N$ is chosen.

\section{Results}
\label{sec:results}

\subsection{Main comparison}
\label{sec:main}

\begin{figure*}[t]
\centering
\includegraphics[width=0.75\textwidth]{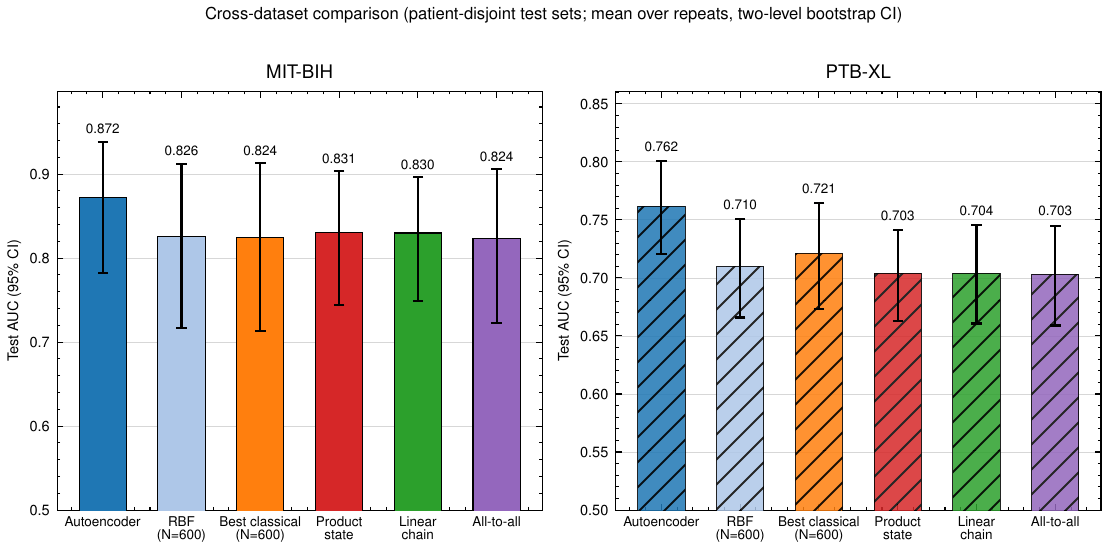}
\caption{Test \AUROC of the main models on both datasets, with 95\% two-level bootstrap intervals. The quantum kernels are close to the tuned classical kernels and below reconstruction error.}
\label{fig:cross}
\end{figure*}

Table~\ref{tab:main} lists the locked models on both test sets, and Fig.~\ref{fig:cross} shows the main rows.

\begin{table*}[t]
\centering
\caption{{AUC on MIT-BIH and PTB-XL, computed on a fixed balanced 720-event test sample (mean across five repeats with different RNG seeds $\pm$ standard deviation across five test folds, averaged over repeats), with 95\% two-level bootstrap intervals in brackets. Autoencoder: the per-beat reconstruction error is used as the anomaly score. Matched-budget models use the same 600 training beats as the quantum kernels. All configurations were selected on validation patients. The untuned RBF is a reference only. The five folds are not patient-disjoint.}}
\label{tab:main}
\setlength{\tabcolsep}{6pt}
\begin{tabular}{llcc}
\toprule
\textbf{Budget} & \textbf{Model} & \textbf{\MITBIH AUC} & \textbf{\PTBXL AUC} \\
\midrule
--- & {Autoencoder (reconstruction error)} & 0.872 $\pm$ 0.013 [0.782, 0.939] & 0.762 $\pm$ 0.041 [0.721, 0.801] \\
\midrule
$N=600$ & {Quantum kernel} & 0.821 $\pm$ 0.023 [0.728, 0.898] & 0.715 $\pm$ 0.033 [0.675, 0.753] \\
 & \quad Linear chain & 0.830 $\pm$ 0.022 [0.749, 0.896] & 0.704 $\pm$ 0.029 [0.661, 0.745] \\
 & \quad All-to-all & 0.824 $\pm$ 0.021 [0.723, 0.906] & 0.703 $\pm$ 0.030 [0.659, 0.745] \\
 & \quad Product state & 0.831 $\pm$ 0.022 [0.745, 0.904] & 0.703 $\pm$ 0.038 [0.663, 0.741] \\
 & Best classical kernel & 0.824 $\pm$ 0.028 [0.713, 0.913] & 0.721 $\pm$ 0.033 [0.673, 0.764] \\
 & \quad RBF & 0.826 $\pm$ 0.027 [0.717, 0.912] & 0.710 $\pm$ 0.029 [0.666, 0.750] \\
 & \quad Laplacian & 0.832 $\pm$ 0.019 [0.728, 0.919] & 0.699 $\pm$ 0.031 [0.656, 0.740] \\
 & \quad Rational quadratic & 0.833 $\pm$ 0.018 [0.732, 0.917] & 0.693 $\pm$ 0.033 [0.650, 0.735] \\
 & Isolation forest & 0.842 $\pm$ 0.019 [0.751, 0.918] & 0.673 $\pm$ 0.029 [0.630, 0.715] \\
 & Local outlier factor & 0.777 $\pm$ 0.045 [0.666, 0.877] & 0.711 $\pm$ 0.037 [0.672, 0.750] \\
 & RBF, untuned (reference) & 0.829 $\pm$ 0.019 [0.738, 0.903] & 0.632 $\pm$ 0.032 [0.578, 0.683] \\
\midrule
All data & RBF & 0.825 $\pm$ 0.019 [0.705, 0.918] & 0.765 $\pm$ 0.026 [0.727, 0.801] \\
 & Isolation forest & 0.845 $\pm$ 0.019 [0.755, 0.919] & 0.671 $\pm$ 0.030 [0.628, 0.712] \\
 & Local outlier factor & 0.763 $\pm$ 0.028 [0.621, 0.873] & 0.721 $\pm$ 0.046 [0.684, 0.757] \\
\bottomrule
\end{tabular}
\end{table*}

On \MITBIH the quantum kernels and the classical kernels are hard to tell apart. The best quantum kernel is 0.003 below the best classical kernel, with an interval that includes zero (Table~\ref{tab:stats}). The same holds for every other matched-budget and all-data comparison. The untuned RBF reference is not distinguishable from the tuned ones here ($-0.008$, CI $-0.037$ to $0.016$). {The autoencoder} has the highest \AUROC, but its paired difference to the best quantum kernel is not significant. The best quantum kernel was an all-to-all circuit in four of the five repeats and a linear chain in one, yet it scores slightly below the fixed topologies. The validation set holds only six records, and the top of 360 configurations on it does not carry over perfectly to the test patients. On \PTBXL the reverse happens: Q-best (0.715) is above all three fixed topologies (0.703 to 0.704), because validation picks a different topology in different seeds. The gaps range from 0.003 to 0.012 and are smaller than the fold-to-fold spread.

On \PTBXL the picture depends on the baseline. The best quantum kernel beats the untuned RBF reference by 0.083 (CI 0.052 to 0.118). It is also ahead of the tuned Laplacian ($+0.016$), rational-quadratic ($+0.022$) and isolation-forest ($+0.042$) models, all with Holm-adjusted $p<0.04$. It does not beat the best classical kernel ($-0.006$, CI $-0.040$ to $0.020$), and it is below the RBF trained on all data ($-0.050$) and below reconstruction error ($-0.046$). The kernel chosen as best classical was the RBF in four seeds and the cosine kernel in one.

\begin{table*}[t]
\centering
\caption{Paired differences in test \AUROC (first model minus second) with 95\% bootstrap interval and Holm-adjusted two-sided bootstrap $p$ value. Families: topology (3 tests), best classical (1), matched budget (6) and all data {and the autoencoder} (4). Only some rows of the last two families are shown. The Q-best $-$ RBF, tuned and untuned rows belong to the matched-budget family.}
\label{tab:stats}
\setlength{\tabcolsep}{9pt}
\begin{tabular}{lcccc}
\toprule
 & \multicolumn{2}{c}{\textbf{\MITBIH}} & \multicolumn{2}{c}{\textbf{\PTBXL}} \\
\textbf{Comparison} & $\Delta$\AUROC [95\% CI] & $p$ & $\Delta$\AUROC [95\% CI] & $p$ \\
\midrule
Linear chain $-$ product state & $-$0.001 [$-$0.032, 0.031] & 1.00 & 0.001 [$-$0.022, 0.019] & 1.00 \\
All-to-all $-$ product state & $-$0.007 [$-$0.032, 0.018] & 1.00 & $-$0.0005 [$-$0.026, 0.021] & 1.00 \\
Linear chain $-$ all-to-all & 0.006 [$-$0.037, 0.048] & 1.00 & 0.001 [$-$0.011, 0.013] & 1.00 \\
\midrule
Q-best $-$ best classical kernel & $-$0.003 [$-$0.038, 0.034] & 0.68 & $-$0.006 [$-$0.040, 0.020] & 0.75 \\
Q-best $-$ RBF, tuned & $-$0.005 [$-$0.038, 0.032] & 1.00 & 0.006 [$-$0.010, 0.021] & 0.92 \\
Q-best $-$ RBF, untuned & $-$0.008 [$-$0.037, 0.016] & 1.00 & 0.083 [0.052, 0.118] & $<0.001$ \\
Q-best $-$ RBF, all data & $-$0.004 [$-$0.041, 0.044] & 0.66 & $-$0.050 [$-$0.076, $-$0.023] & 0.004 \\
Q-best $-$ {Autoencoder} & $-$0.051 [$-$0.144, 0.043] & 0.66 & $-$0.046 [$-$0.086, $-$0.006] & 0.045 \\
\bottomrule
\end{tabular}
\end{table*}

\subsection{Entanglement and depth}
\label{sec:entanglement}

We found no change in \AUROC from adding entangling gates on either dataset (Table~\ref{tab:stats}). All point estimates of the topology differences are below 0.008 and all Holm-adjusted $p$ values equal 1.00. The intervals are not narrow, though. They extend to about $\pm0.05$ on \MITBIH and $\pm0.03$ on \PTBXL, so small effects cannot be excluded. Linear chain and all-to-all connectivity are not distinguished either. Table~\ref{tab:depth} shows the \AUROC by topology and depth, using the angle range and $\nu$ chosen on validation for each cell. No topology wins consistently. On \MITBIH the product state is best up to $L=3$ and the linear chain at $L=4$. On \PTBXL all cells rise slowly with depth. The seed-to-seed spread (0.009 to 0.032 on \MITBIH, 0.008 to 0.024 on \PTBXL) is larger than most differences between cells.

\begin{table}[t]
\centering
\caption{Test \AUROC (mean over {five repeats with different RNG seeds}) by depth $L$ and topology, with angle range and $\nu$ selected on validation per cell. At $L=1$ all topologies are the same circuit.}
\label{tab:depth}
\small
\setlength{\tabcolsep}{4pt}
\begin{tabular}{lcccccc}
\toprule
 & \multicolumn{3}{c}{\textbf{\MITBIH}} & \multicolumn{3}{c}{\textbf{\PTBXL}} \\
$L$ & Prod. & Lin. & All & Prod. & Lin. & All \\
\midrule
1 & 0.842 & --- & --- & 0.685 & --- & --- \\
2 & 0.834 & 0.832 & 0.816 & 0.691 & 0.687 & 0.694 \\
3 & 0.837 & 0.832 & 0.826 & 0.695 & 0.696 & 0.699 \\
4 & 0.826 & 0.842 & 0.836 & 0.703 & 0.704 & 0.701 \\
\bottomrule
\end{tabular}
\end{table}

\begin{figure*}[t]
\centering
\includegraphics[width=0.75\textwidth]{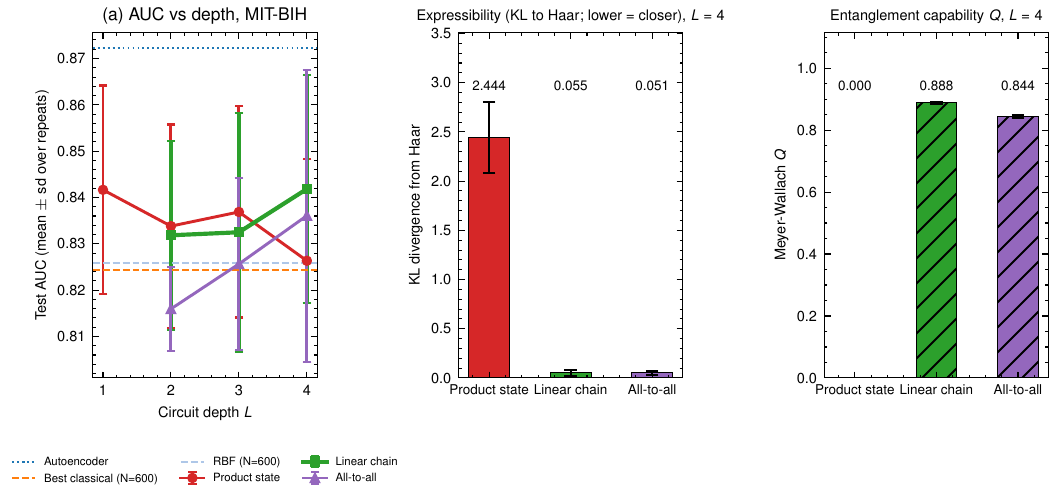}
\caption{(a) Test \AUROC against circuit depth on \MITBIH (mean $\pm$ sd over {repeats}), with the reconstruction error and two classical baselines as reference lines. (b) Expressibility at $L=4$, measured as KL divergence to Haar-random states \cite{sim2019}, lower is closer (mean $\pm$ sd over 10 Monte Carlo repetitions). (c) Meyer--Wallach entanglement capability $Q$ at $L=4$ \cite{meyerwallach2002}. Both are computed for angles drawn uniformly from $[0,2\pi]$, not for the restricted range used on the data.}
\label{fig:trend}
\end{figure*}

Circuit diagnostics on \MITBIH at $L=4$ agree with this picture (Fig.~\ref{fig:trend}). For random angles, the linear chain and the all-to-all circuit both produce states close to Haar-random (KL divergence 0.055 and 0.051, against 2.44 for the product state) and have a similar Meyer--Wallach entanglement capability (0.89 and 0.84). The entangled kernels have a much larger effective rank than the product-state kernel (53 and 50 against 20) and a smaller gap between within-class and between-class similarity (0.047 and 0.054 against 0.086). Their centered kernel-target alignment \cite{cortes2012} is also lower (0.238 and 0.262 against 0.318). These values are means over 200 draws of 150 test events, for the locked circuits of one autoencoder seed. This is the pattern one expects when kernel values concentrate \cite{thanasilp2022}, but we did not measure the concentration of the kernel values directly. The same pattern appears on \PTBXL (effective rank 10 for the product state, 25 and 21 for the entangled circuits). These diagnostics did not predict the \AUROC, and we do not claim that they explain the null result.

\subsection{Training size}
\label{sec:ntrain}

\begin{figure}[tbp]
\centering
\includegraphics[width=0.95\columnwidth]{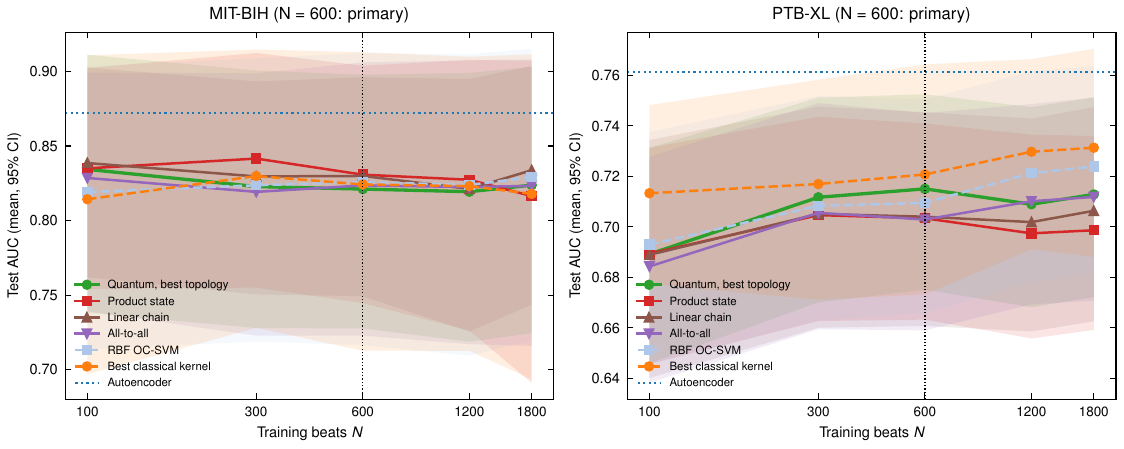}
\caption{Test \AUROC against training size $N$ with all hyperparameters re-selected on validation data at each $N$ (mean over {five repeats with different RNG seeds}, shaded 95\% intervals). The vertical line marks the primary budget $N=600$.}
\label{fig:ntrain}
\end{figure}

Fig.~\ref{fig:ntrain} shows the \AUROC as a function of $N$ when all hyperparameters are selected again at every size. Nothing changes much. On \PTBXL no model gains more than about 0.03 between $N=100$ and $N=1800$. The best quantum kernel goes from 0.689 to 0.713 and the RBF from 0.693 to 0.724. On \MITBIH the classical models stay between 0.81 and 0.83, and the best quantum kernel between 0.819 and 0.834. At no size does the best quantum kernel differ from the best classical kernel (unadjusted $p\ge0.44$ on \MITBIH and $p\ge0.056$ on \PTBXL). Small training sets, where a quantum kernel might plausibly help, show no advantage either.

\subsection{Per class and operating point}
\label{sec:clinical}

Table~\ref{tab:class} shows the \AUROC of each anomaly class against normal events on \MITBIH. For ventricular beats the kernel methods reach 0.90 to 0.92, against 0.89 for reconstruction error. For supraventricular beats all kernel methods are lower (0.68 to 0.74 against 0.857). Nearly all supraventricular beats of the test records (1{,}382 of 1{,}782) come from record 232, so this class says little about patients in general.

\begin{table}[t]
\centering
\caption{\MITBIH test \AUROC per class against the 360 normal events of the test sample (mean over {five repeats with different RNG seeds}). $n$: events of the class in the sample. Best cl.: best classical kernel, $N=600$.}
\label{tab:class}
\small
\setlength{\tabcolsep}{4pt}
\begin{tabular}{lccccc}
\toprule
\textbf{Class} & $n$ & {Autoencoder} & Q-best & Linear & Best cl. \\
\midrule
S & 131 & 0.857 & 0.703 & 0.735 & 0.682 \\
V & 207 & 0.892 & 0.905 & 0.899 & 0.921 \\
F & 22 & 0.771 & 0.738 & 0.751 & 0.766 \\
\bottomrule
\end{tabular}
\end{table}

Table~\ref{tab:op} gives the operating point when the threshold is fixed on validation data for 80\% sensitivity. On \PTBXL the threshold transfers well. On \MITBIH it does not. The sensitivity on the test records is only 36\% for reconstruction error and 60\% to 66\% for the kernels. The validation and test patients differ enough that a threshold from six records is unreliable. At a prevalence of 5\%, all models have a positive predictive value below 0.22 on \MITBIH and at most 0.10 on \PTBXL.

\begin{table}[t]
\centering
\caption{Test performance at the threshold fixed on validation data for 80\% sensitivity (mean over {five repeats with different RNG seeds}). FA: false alarms per 1{,}000 normal events. PPV: positive predictive value at 5\% prevalence.}
\label{tab:op}
\small
\setlength{\tabcolsep}{2pt}
\begin{tabular}{lcccccccc}
\toprule
 & \multicolumn{4}{c}{\textbf{\MITBIH}} & \multicolumn{4}{c}{\textbf{\PTBXL}} \\
 & Sens. & Spec. & FA & PPV & Sens. & Spec. & FA & PPV \\
\midrule
{Autoencoder} & 0.36 & 0.93 & 69 & 0.21 & 0.80 & 0.57 & 434 & 0.09 \\
Q-best & 0.65 & 0.82 & 179 & 0.16 & 0.77 & 0.52 & 479 & 0.08 \\
Best cl. & 0.62 & 0.84 & 161 & 0.17 & 0.77 & 0.51 & 489 & 0.08 \\
RBF, all & 0.60 & 0.86 & 144 & 0.18 & 0.79 & 0.63 & 375 & 0.10 \\
\bottomrule
\end{tabular}
\end{table}

\subsection{Dense encoding and noise}
\label{sec:dense}

As a post hoc extension, after the first results we also ran the two-features-per-qubit encoding of Belis et al. \cite{belis2024} on 8 qubits with a 16-dimensional latent and depths up to 7, with the same protocol as above. Its quantum grid is twice as large (756 configurations, 21 circuits), which favors the quantum side. The outcome is similar (Table~\ref{tab:dense}). On \MITBIH the best quantum kernel reaches 0.855 and the best classical kernel 0.869 ($-0.014$, CI $-0.054$ to $0.019$). On \PTBXL the difference is $-0.006$ (CI $-0.042$ to $0.025$), and the best quantum kernel is below the RBF trained on all data ($-0.026$, CI $-0.042$ to $-0.010$, Holm $p=0.009$). The linear chain is above the product state at every depth on \MITBIH, by 0.02 to 0.07, and on \PTBXL, by 0.005 to 0.024 (in this encoding the entangling block sits between two data gates, so the topologies already differ at $L=1$). The product state also loses accuracy with depth on \MITBIH (0.851 at $L=1$, 0.804 at $L=7$), while the linear chain stays near 0.87. The topology comparison is not significant on either dataset ($+0.018$, CI $-0.027$ to $0.068$ on \MITBIH, and $+0.011$, CI $-0.008$ to $0.029$ on \PTBXL), and we did not test the depth-wise differences. The pattern is consistent with a small benefit of entangling gates in this encoding, which our data neither confirm nor exclude. Classical models also improve with the larger latent (RBF at $N=600$ from 0.826 to 0.871 on \MITBIH), so the gain over the angle encoding cannot be attributed to the feature map.

\begin{table}[t]
\centering
\caption{Dense-encoding extension (post hoc), 16-dimensional latent, test \AUROC (mean over {five repeats with different RNG seeds}). The 95\% intervals are 0.770 to 0.922 (Q-best) and 0.792 to 0.932 (best classical) on \MITBIH, and 0.693 to 0.771 and 0.701 to 0.776 on \PTBXL.}
\label{tab:dense}
\small
\setlength{\tabcolsep}{6pt}
\begin{tabular}{lcc}
\toprule
\textbf{Model} & \textbf{\MITBIH AUC} & \textbf{\PTBXL AUC} \\
\midrule
{Autoencoder} & 0.884 & 0.774 \\
Q-best & 0.855 & 0.733 \\
Linear chain & 0.872 & 0.737 \\
Product state & 0.854 & 0.726 \\
Best classical kernel & 0.869 & 0.739 \\
RBF, all data & 0.873 & 0.759 \\
\bottomrule
\end{tabular}
\end{table}

Turning to noise and hardware cost, a global depolarizing model with finite shots leaves the \AUROC of the validation-selected linear-chain model of one autoencoder seed on \MITBIH ($L=2$) between 0.806 and 0.818 (exact kernel: 0.816), with or without repair of the kernel matrix. This model only rescales the kernel and adds sampling noise, so it is not a hardware test. The fidelity circuit at $L=4$ needs 42 two-qubit gates for the linear chain (depth 88) and 586 for all-to-all connectivity (depth 992, after routing on a heavy-hex layout from 168 logical CNOT gates), and a 600-beat training kernel needs 179{,}700 circuits. That is far more than current devices execute reliably for the all-to-all circuit.

{
\subsection{Reassessment of the classical baseline on the original HEP data}
\label{sec:hep_reassessment}

To examine whether the dependence on classical baseline selection extends beyond ECG data, we revisited the publicly available high-energy physics (HEP) anomaly-detection data of Belis et al. \cite{belis2024,belis2023code}. We first reproduced their comparison for the $A\to HZ\to ZZZ$ signal, using a linear CNOT chain, $L=3$, $\nu=0.01$, and 600 training events. At a true-positive rate (TPR) of 0.8, the inverse false-positive rates ($1/\mathrm{FPR}$) were 37.7 for the quantum kernel and 10.1 for the default RBF baseline, close to the published 38.98 and 11.68. Thus, the original performance difference is reproducible under the specified settings.

We next selected the classical kernel on validation events rather than using the default RBF with \texttt{gamma="scale"} ($\gamma=0.274$ on these data). The best RBF and the best kernel overall, a Laplacian kernel ($\gamma=1.0$), were locked on validation. Quantum hyperparameters were also selected on validation events. {Hyperparameters were selected on validation events from one signal family and evaluated on different signal families, to examine transfer without optimizing directly on the evaluated signal. This is a deliberately different validation protocol from the original model-independent analysis.} Six random selections of 600 training events (seeds 42--47) were considered; the hyperparameters were selected once, using seed 42, and held fixed for the other draws. The latent dimension was eight and $\nu=0.01$ throughout. These HEP tests are distinct from the balanced 720-event ECG evaluation.

Table~\ref{tab:hep_reassessment} summarizes the comparison. For $A\to HZ\to ZZZ$ at 3.5 TeV, the tuned RBF reached an AUC of 0.982 and the Laplacian kernel 0.983, compared with 0.977 for the validation-selected quantum kernel, 0.964 for the original quantum configuration, and 0.919 for the default RBF. At TPR $=0.8$, the corresponding $1/\mathrm{FPR}$ values were 51.1, 55.5, 51.3, 35.5, and 9.5. The validation-selected quantum kernel and the tuned RBF are therefore equivalent in $1/\mathrm{FPR}$, while the classical kernels are ahead in AUC. For the narrow graviton at 3.5 TeV, the tuned RBF reached AUC 0.9972 and the Laplacian 0.9975, compared with 0.9965 for the original quantum configuration. The latter nevertheless had a larger point estimate of $1/\mathrm{FPR}$ (630 versus 424 and 472), with substantial uncertainty (approximately $\pm 212$ for the quantum estimate). We therefore emphasize AUC and treat the extreme ROC tail cautiously. {The broad-graviton case at 1.5 TeV was substantially harder to discriminate and provides a weaker basis for comparison. AUC is the area under the receiver operating characteristic (ROC) curve; the inverse-FPR metric probes a single operating point and is less stable in the extreme ROC tail.}

For the two more informative signal families, the quantum-minus-tuned-classical AUC difference was negative for all six training draws, for both the tuned RBF and the Laplacian kernel. These draws probe training-sample variation at fixed selected hyperparameters, not uncertainty in the model-selection step. Moreover, the selected quantum depth reached the search boundary $L=7$ in the reported comparisons; larger depths were not assessed. The bootstrap intervals for test events likewise do not incorporate variability in hyperparameter selection or training draws. The analysis is therefore limited to these data, feature dimensions, training budget, and parameter ranges.

{Belis et al. compared several classical kernels and explored $\nu$; our narrower observation concerns the default RBF bandwidth $\gamma$ in the released reference code. Their choice to avoid signal-specific tuning is appropriate to their model-independent objective. In our HEP sensitivity analysis, we likewise fix $\nu=0.01$ and select other hyperparameters on one signal family before testing transfer to other families. The original numerical comparison of Belis et al. is reproduced, not contradicted.} Our additional comparison shows that its observed advantage over the default RBF baseline need not persist when the classical kernel is tuned on validation data. This concerns predictive discrimination under the investigated protocol, not computational quantum advantage.}

\begin{table*}[t]

\caption{Reassessment of the HEP benchmark of Belis et al. \cite{belis2024}. AUC is the primary metric; $1/\mathrm{FPR}$ is evaluated at TPR $=0.8$. {Values are from our independent reanalysis of the publicly released HEP data for the indicated settings. Mean over six training draws.} The narrow-graviton tail estimate for the original quantum model is noisy.}
\label{tab:hep_reassessment}
\centering
\begin{tabular}{llcc}
\toprule
Signal & Model & AUC & $1/\mathrm{FPR}$ \\
\midrule
$A\to HZ\to ZZZ$, 3.5 TeV & Tuned RBF & 0.982 & 51.1 \\
 & Tuned Laplacian & 0.983 & 55.5 \\
 & Validation-selected quantum & 0.977 & 51.3 \\
 & Original quantum configuration & 0.964 & 35.5 \\
 & Default RBF & 0.919 & 9.5 \\
\addlinespace
Narrow graviton, 3.5 TeV & Tuned RBF & 0.9972 & 424 \\
 & Tuned Laplacian & 0.9975 & 472 \\
 & Original quantum configuration & 0.9965 & $630\ (\pm 212)$ \\
 & Validation-selected quantum & 0.994 & 124 \\
 & Default RBF & 0.991 & 243 \\
\addlinespace
Broad graviton, 1.5 TeV & Tuned RBF & 0.65 & 1.6 \\
 & Tuned Laplacian & 0.67 & 1.7 \\
 & Validation-selected quantum & 0.58--0.61 & 1.3--1.4 \\
 & Default RBF & 0.45 & 1.2 \\
\bottomrule
\end{tabular}
\end{table*}

\section{Discussion}
\label{sec:discussion}

The main finding is that the ranking of quantum and classical kernels depends on the baseline. On \PTBXL the gain over an untuned RBF is large and significant (+0.083). The same kernel does not beat a tuned classical kernel, and it is well below an RBF trained on all data. On \MITBIH even the untuned RBF does as well. This comparison on one ECG dataset illustrates how an untuned baseline can inflate an apparent quantum gain, a risk that Bowles et al. \cite{bowles2024} also point out. The quantum search (360 configurations) and the classical search (378 configurations) had similar size, though their structure differs.

{The ECG and collider experiments address the same benchmarking question in two distinct data domains. Their comparison shows that a performance advantage relative to a particular classical reference can depend on the tuning protocol; it does not establish that the original study performed no classical optimization.} The substantial improvement over the default RBF kernel on PTB-XL disappears under systematic classical hyperparameter optimization, despite using the same quantum model and evaluation sample. {The direct HEP reassessment in Sec.~\ref{sec:hep_reassessment} strengthens this interpretation: the original quantum and default-RBF results are reproduced, but a validation-tuned classical kernel matches or exceeds the quantum AUC for the informative signals examined. This is a sensitivity of the benchmark to model selection, not an error in the published quantum calculations.}

We found no benefit from entangling gates in the angle encoding, within the uncertainty stated above. In the dense encoding the linear chain was ahead of the product state at every depth, without reaching significance. This does not show that entanglement is useless, and it does not show that it helps. We varied the whole feature map, and adding CNOT gates changes the geometry of the kernel in ways that have nothing to do with entanglement as a resource. What we can say is that, in this family of circuits and for these data, the entangling feature maps performed no better than a product-state map. All kernels were simulated exactly on a classical computer, and we give no hardness argument, so none of our results concerns computational quantum advantage.

Reconstruction error had the highest point estimate on \MITBIH, where its difference to the best quantum kernel is not significant, and a similar value to the all-data RBF on \PTBXL, where it is above the best quantum kernel (Holm $p=0.045$, a marginal result). It uses the decoder and therefore more information than the eight latent values that enter the kernels. It does not answer the same question as the kernel comparison, but it is a reminder that a kernel on a compressed representation is not the most effective route here.

Our study has several limitations. Firstly, the \MITBIH test set has 21 records and the validation set six, so the intervals are wide and model selection is noisy. {The 720-event ECG test sample follows the default option of the released Belis code, rather than the $10^5$-event main HEP evaluation, and adds sampling noise of its own}, with a fold standard deviation of 0.013 to 0.046 depending on the model, and it holds only 22 fusion beats. Validation anomalies are mostly ventricular (1{,}786 of 2{,}019), so hyperparameters are tuned mainly for ventricular beats, while most supraventricular test beats come from one record (record 232, in which 1{,}382 of 1{,}780 beats are atrial premature beats). Each record is normalized with its own statistics, which uses no labels but needs the whole recording and is therefore an offline step. The selected $\nu$ often sits at the lower edge of the grid (0.01 on \MITBIH, for quantum and classical kernels alike), and a wider grid might change individual numbers. The quantum search used four angle ranges and depths up to four, and the selected values often sit at the edge of this grid, so a finer or deeper search could give the quantum kernels somewhat higher scores. The test patients were also seen at project level, because an earlier run scored every test beat and the dense arm was added after the first results. The fixed-threshold results on \MITBIH show a clear shift between validation and test patients. The \AUROC also drops from validation to test for every model (from 0.910 to 0.821 for Q-best and from 0.938 to 0.872 for reconstruction error), which is consistent with ranking hundreds of configurations on six records, and the same selection acts on both sides of the comparison. We used only 8 qubits, a single autoencoder architecture and a simplified noise model. Other classical alternatives, such as random features \cite{rahimi2007}, Nystr{\"o}m approximations \cite{williams2001} and neural tangent kernels \cite{jacot2018}, were not tested. The dense-encoding results are post hoc. On \PTBXL the labels belong to recordings, not beats, which lowers beat-level scores for every model. Future work could test projected quantum kernels with local measurements, which avoid some sources of concentration \cite{huang2021,thanasilp2022}, and real hardware with error mitigation.

\section{Conclusion}
\label{sec:conclusion}

With patient-disjoint splits, exact kernels and every model tuned on the same validation patients, entangling quantum kernels could not be told apart from the best tuned classical kernel on either dataset. The upper ends of the intervals rule out an advantage of the best quantum kernel larger than about 0.03 on MIT-BIH and 0.02 on PTB-XL. We detected no benefit of entangling gates, but small effects cannot be excluded, and the post hoc dense encoding shows a non-significant tendency in their favor that we regard as inconclusive. The clear gain over an untuned RBF on PTB-XL disappeared once the classical model was tuned, and an RBF trained on all data was significantly better there. Reconstruction error had the highest AUC on MIT-BIH, without a significant difference to the best quantum kernel, and a value similar to the best all-data kernel on PTB-XL. Claims of quantum kernel advantage in this setting therefore need tuned classical baselines and patient-level evaluation to be credible. {The complementary HEP reanalysis reproduces the published comparison while showing that validation-based tuning of the classical kernel (RBF or Laplacian) removes the observed AUC advantage in the investigated benchmark settings.}

\section*{Author Contributions}
\noindent
\textbf{G.~Kritopoulos:} Conceptualization (equal); Formal analysis (equal); Investigation (equal); Methodology (equal); Software (equal); Visualization (equal); Writing -- original draft preparation and revision (equal).\\[0.3em]
\textbf{G.~Neofotistos:} Conceptualization (equal); Methodology (equal); Supervision (equal); Validation (equal); Writing -- review and editing (equal).\\[0.3em]
\textbf{G.~D.~Barmparis:} Conceptualization (equal); Investigation (equal); Supervision (equal); Validation (equal); Writing -- review \& editing (equal).\\[0.3em]
\textbf{G.~P.~Tsironis:} Conceptualization (equal); Funding acquisition (equal); Investigation (equal); Supervision (equal); Validation (equal); Writing -- review \& editing (equal).

\section*{Funding}
We acknowledge the Department of Navy award N629092412119 issued by the Office of Naval Research Global, USA.

\section*{Data Availability}
The MIT-BIH Arrhythmia Database and PTB-XL are publicly available through PhysioNet (\url{https://physionet.org/}). The code, the record lists of every partition, the random seeds and the scripts that regenerate all results will be made publicly available after acceptance of the paper. Until then, they can be requested from the corresponding author by email (georgios.kritopoulos@tum.de).

\section*{Use of AI Tools}
The authors used Claude Sonnet (Anthropic) as a writing and programming assistant. It helped to test the analysis code and to edit the manuscript. The authors designed the study, ran the experiments, reviewed the results, the text and the references, and took full responsibility for the content of this paper.

\vspace{1.5\baselineskip}

\section*{Conflicts of Interest}
The authors declare no conflicts of interest.

\bibliographystyle{apsrev4-2}
\bibliography{quantum_arrhythmia_refs}

@article{havlicek2019,
  author  = {Havl{\'i}{\v{c}}ek, Vojt{\v{e}}ch and C{\'o}rcoles, Antonio D. and Temme, Kristan and Harrow, Aram W. and Kandala, Abhinav and Chow, Jerry M. and Gambetta, Jay M.},
  title   = {Supervised learning with quantum-enhanced feature spaces},
  journal = {Nature},
  volume  = {567},
  number  = {7747},
  pages   = {209--212},
  year    = {2019},
  doi     = {10.1038/s41586-019-0980-2}
}

@article{schuld2019,
  author  = {Schuld, Maria and Killoran, Nathan},
  title   = {Quantum Machine Learning in Feature Hilbert Spaces},
  journal = {Physical Review Letters},
  volume  = {122},
  number  = {4},
  pages   = {040504},
  year    = {2019},
  doi     = {10.1103/PhysRevLett.122.040504}
}

@article{thanasilp2022,
  author  = {Thanasilp, Supanut and Wang, Samson and Cerezo, M. and Holmes, Zo{\"e}},
  title   = {Exponential concentration in quantum kernel methods},
  journal = {Nature Communications},
  volume  = {15},
  pages   = {5200},
  year    = {2024},
  doi     = {10.1038/s41467-024-49287-w}
}

@misc{bowles2024,
  author        = {Bowles, Joseph and Ahmed, Shahnawaz and Schuld, Maria},
  title         = {Better than classical? {T}he subtle art of benchmarking quantum machine learning models},
  year          = {2024},
  eprint        = {2403.07059},
  archivePrefix = {arXiv},
  primaryClass  = {quant-ph}
}

@article{goldberger2000,
  author  = {Goldberger, Ary L. and Amaral, Luis A. N. and Glass, Leon and Hausdorff, Jeffrey M. and Ivanov, Plamen Ch. and Mark, Roger G. and Mietus, Joseph E. and Moody, George B. and Peng, Chung-Kang and Stanley, H. Eugene},
  title   = {{PhysioBank}, {PhysioToolkit}, and {PhysioNet}: Components of a New Research Resource for Complex Physiologic Signals},
  journal = {Circulation},
  volume  = {101},
  number  = {23},
  pages   = {e215--e220},
  year    = {2000},
  doi     = {10.1161/01.CIR.101.23.e215}
}

@article{shan2022,
  author  = {Shan, Lianfeng and Li, Yu and Jiang, Hua and Zhou, Peng and Niu, Jing and Liu, Ran and Wei, Yuanyuan and Peng, Jiao and Yu, Huizhen and Sha, Xianzheng and Chang, Shijie},
  title   = {Abnormal {ECG} detection based on an adversarial autoencoder},
  journal = {Frontiers in Physiology},
  volume  = {13},
  pages   = {961724},
  year    = {2022},
  doi     = {10.3389/fphys.2022.961724}
}

@article{ozpolat2023,
  author  = {Ozpolat, Zeynep and Karabatak, Murat},
  title   = {Performance Evaluation of Quantum-Based Machine Learning Algorithms for Cardiac Arrhythmia Classification},
  journal = {Diagnostics},
  volume  = {13},
  number  = {6},
  pages   = {1099},
  year    = {2023},
  doi     = {10.3390/diagnostics13061099}
}

@article{lomoio2025,
  author  = {Lomoio, Ugo and Vizza, Patrizia and Giancotti, Raffaele and Petrolo, Salvatore and Flesca, Sergio and Boccuto, Fabiola and Guzzi, Pietro Hiram and Veltri, Pierangelo and Tradigo, Giuseppe},
  title   = {A convolutional autoencoder framework for {ECG} signal analysis},
  journal = {Heliyon},
  volume  = {11},
  number  = {2},
  pages   = {e41517},
  year    = {2025},
  doi     = {10.1016/j.heliyon.2024.e41517}
}

@article{salehi2026,
  author  = {Salehi, Arman and Goudarzi, Hamid Reza and Heydarian, Ashkan},
  title   = {Quantum angle--distance kernel for {ECG} classification and anomaly detection: a quantum-inspired framework for biomedical signal analysis},
  journal = {BioData Mining},
  volume  = {19},
  pages   = {14},
  year    = {2026},
  doi     = {10.1186/s13040-026-00519-3}
}

@article{belis2024,
  author  = {Belis, Vasilis and Wo{\'z}niak, Kinga Anna and Puljak, Ema and Barkoutsos, Panagiotis and Dissertori, G{\"u}nther and Grossi, Michele and Pierini, Maurizio and Reiter, Florentin and Tavernelli, Ivano and Vallecorsa, Sofia},
  title   = {Quantum anomaly detection in the latent space of proton collision events at the {LHC}},
  journal = {Communications Physics},
  volume  = {7},
  number  = {1},
  pages   = {334},
  year    = {2024},
  doi     = {10.1038/s42005-024-01811-6}
}

@article{sim2019,
  author  = {Sim, Sukin and Johnson, Peter D. and Aspuru-Guzik, Al{\'a}n},
  title   = {Expressibility and Entangling Capability of Parameterized Quantum Circuits for Hybrid Quantum-Classical Algorithms},
  journal = {Advanced Quantum Technologies},
  volume  = {2},
  number  = {12},
  pages   = {1900070},
  year    = {2019},
  doi     = {10.1002/qute.201900070}
}

@article{perez2020,
  author  = {P{\'e}rez-Salinas, Adri{\'a}n and Cervera-Lierta, Alba and Gil-Fuster, Elies and Latorre, Jos{\'e} I.},
  title   = {Data re-uploading for a universal quantum classifier},
  journal = {Quantum},
  volume  = {4},
  pages   = {226},
  year    = {2020},
  doi     = {10.22331/q-2020-02-06-226}
}

@article{wagner2020,
  author  = {Wagner, Patrick and Strodthoff, Nils and Bousseljot, Ralf-Dieter and Kreiseler, Dieter and Lunze, Fatima I. and Samek, Wojciech and Schaeffter, Tobias},
  title   = {{PTB-XL}, a large publicly available electrocardiography dataset},
  journal = {Scientific Data},
  volume  = {7},
  number  = {1},
  pages   = {154},
  year    = {2020},
  doi     = {10.1038/s41597-020-0495-6}
}

@article{scholkopf2001,
  author  = {Sch{\"o}lkopf, Bernhard and Platt, John C. and Shawe-Taylor, John and Smola, Alex J. and Williamson, Robert C.},
  title   = {Estimating the Support of a High-Dimensional Distribution},
  journal = {Neural Computation},
  volume  = {13},
  number  = {7},
  pages   = {1443--1471},
  year    = {2001},
  doi     = {10.1162/089976601750264965}
}

@article{preskill2018,
  author  = {Preskill, John},
  title   = {Quantum Computing in the {NISQ} era and beyond},
  journal = {Quantum},
  volume  = {2},
  pages   = {79},
  year    = {2018},
  doi     = {10.22331/q-2018-08-06-79}
}

@inproceedings{kubler2021,
  author    = {K{\"u}bler, Jonas M. and Buchholz, Simon and Sch{\"o}lkopf, Bernhard},
  title     = {The Inductive Bias of Quantum Kernels},
  booktitle = {Advances in Neural Information Processing Systems 34 (NeurIPS 2021)},
  pages     = {12661--12673},
  year      = {2021},
  url       = {https://arxiv.org/abs/2106.03747}
}

@article{huang2021,
  author  = {Huang, Hsin-Yuan and Broughton, Michael and Mohseni, Masoud and Babbush, Ryan and Boixo, Sergio and Neven, Hartmut and McClean, Jarrod R.},
  title   = {Power of data in quantum machine learning},
  journal = {Nature Communications},
  volume  = {12},
  pages   = {2631},
  year    = {2021},
  doi     = {10.1038/s41467-021-22539-9}
}

@article{meyerwallach2002,
  author  = {Meyer, David A. and Wallach, Nolan R.},
  title   = {Global entanglement in multiparticle systems},
  journal = {Journal of Mathematical Physics},
  volume  = {43},
  number  = {9},
  pages   = {4273--4278},
  year    = {2002},
  doi     = {10.1063/1.1497700}
}

@inproceedings{liu2008,
  author    = {Liu, Fei Tony and Ting, Kai Ming and Zhou, Zhi-Hua},
  title     = {Isolation Forest},
  booktitle = {Proceedings of the 2008 Eighth IEEE International Conference on Data Mining (ICDM)},
  pages     = {413--422},
  year      = {2008},
  doi       = {10.1109/ICDM.2008.17}
}

@article{pedregosa2011,
  author  = {Pedregosa, Fabian and Varoquaux, Ga{\"e}l and Gramfort, Alexandre and Michel, Vincent and Thirion, Bertrand and Grisel, Olivier and Blondel, Mathieu and Prettenhofer, Peter and Weiss, Ron and Dubourg, Vincent and Vanderplas, Jake and Passos, Alexandre and Cournapeau, David and Brucher, Matthieu and Perrot, Matthieu and Duchesnay, {\'E}douard},
  title   = {Scikit-learn: Machine Learning in {P}ython},
  journal = {Journal of Machine Learning Research},
  volume  = {12},
  pages   = {2825--2830},
  year    = {2011}
}

@inproceedings{kingma2015,
  author    = {Kingma, Diederik P. and Ba, Jimmy},
  title     = {Adam: A Method for Stochastic Optimization},
  booktitle = {3rd International Conference on Learning Representations (ICLR 2015)},
  year      = {2015},
  url       = {https://arxiv.org/abs/1412.6980}
}

@inproceedings{paszke2019,
  author    = {Paszke, Adam and Gross, Sam and Massa, Francisco and Lerer, Adam and Bradbury, James and Chanan, Gregory and Killeen, Trevor and Lin, Zeming and Gimelshein, Natalia and Antiga, Luca and Desmaison, Alban and K{\"o}pf, Andreas and Yang, Edward and DeVito, Zachary and Raison, Martin and Tejani, Alykhan and Chilamkurthy, Sasank and Steiner, Benoit and Fang, Lu and Bai, Junjie and Chintala, Soumith},
  title     = {{PyTorch}: An Imperative Style, High-Performance Deep Learning Library},
  booktitle = {Advances in Neural Information Processing Systems 32 (NeurIPS 2019)},
  pages     = {8024--8035},
  year      = {2019}
}

@article{cheng2024,
  author  = {Cheng, Siyuan and He, JinZheng and Han, Yuchen and Han, Shaojie and Li, Panpan and Liao, Huanyan and Guo, Jun},
  title   = {Global burden of atrial fibrillation/atrial flutter and its attributable risk factors from 1990 to 2021},
  journal = {EP Europace},
  volume  = {26},
  number  = {7},
  pages   = {euae195},
  year    = {2024},
  doi     = {10.1093/europace/euae195}
}

@inproceedings{williams2001,
  author    = {Williams, Christopher K. I. and Seeger, Matthias},
  title     = {Using the {N}ystr{\"o}m Method to Speed Up Kernel Machines},
  booktitle = {Advances in Neural Information Processing Systems 13 (NIPS 2000)},
  pages     = {682--688},
  year      = {2001}
}

@inproceedings{rahimi2007,
  author    = {Rahimi, Ali and Recht, Benjamin},
  title     = {Random Features for Large-Scale Kernel Machines},
  booktitle = {Advances in Neural Information Processing Systems 20 (NIPS 2007)},
  pages     = {1177--1184},
  year      = {2007}
}

@inproceedings{jacot2018,
  author    = {Jacot, Arthur and Gabriel, Franck and Hongler, Cl{\'e}ment},
  title     = {Neural Tangent Kernel: Convergence and Generalization in Neural Networks},
  booktitle = {Advances in Neural Information Processing Systems 31 (NeurIPS 2018)},
  pages     = {8580--8589},
  year      = {2018}
}

@techreport{aami2012,
  author      = {{Association for the Advancement of Medical Instrumentation}},
  title       = {{ANSI/AAMI EC57:2012} --- Testing and reporting performance results of cardiac rhythm and {ST} segment measurement algorithms},
  institution = {Association for the Advancement of Medical Instrumentation},
  address     = {Arlington, VA},
  year        = {2012}
}

@misc{wfdb2023,
  author = {Xie, Chen and McCullum, Lucas and Johnson, Alistair and Pollard, Tom and Gow, Brian and Moody, Benjamin},
  title  = {Waveform Database Software Package ({WFDB}) for {Python}},
  year   = {2023},
  note   = {Version 4.1.0 (the cited DOI); version 4.3.1 was used},
  doi    = {10.13026/9njx-6322}
}

@inproceedings{kachuee2018,
  author    = {Kachuee, Mohammad and Fazeli, Shayan and Sarrafzadeh, Majid},
  title     = {{ECG} Heartbeat Classification: A Deep Transferable Representation},
  booktitle = {2018 IEEE International Conference on Healthcare Informatics (ICHI)},
  pages     = {443--444},
  year      = {2018},
  doi       = {10.1109/ICHI.2018.00092}
}

@inproceedings{sakurada2014,
  author    = {Sakurada, Mayu and Yairi, Takehisa},
  title     = {Anomaly Detection Using Autoencoders with Nonlinear Dimensionality Reduction},
  booktitle = {Proceedings of the MLSDA 2014 2nd Workshop on Machine Learning for Sensory Data Analysis},
  pages     = {4--11},
  year      = {2014},
  doi       = {10.1145/2689746.2689747}
}

@article{dechazal2004,
  author  = {de Chazal, Philip and O'Dwyer, Maria and Reilly, Richard B.},
  title   = {Automatic Classification of Heartbeats Using {ECG} Morphology and Heartbeat Interval Features},
  journal = {IEEE Transactions on Biomedical Engineering},
  volume  = {51},
  number  = {7},
  pages   = {1196--1206},
  year    = {2004},
  doi     = {10.1109/TBME.2004.827359}
}

@article{shaydulin2022,
  author  = {Shaydulin, Ruslan and Wild, Stefan M.},
  title   = {Importance of kernel bandwidth in quantum machine learning},
  journal = {Physical Review A},
  volume  = {106},
  number  = {4},
  pages   = {042407},
  year    = {2022},
  doi     = {10.1103/PhysRevA.106.042407}
}

@inproceedings{breunig2000,
  author    = {Breunig, Markus M. and Kriegel, Hans-Peter and Ng, Raymond T. and Sander, J{\"o}rg},
  title     = {{LOF}: Identifying Density-Based Local Outliers},
  booktitle = {Proceedings of the 2000 ACM SIGMOD International Conference on Management of Data},
  pages     = {93--104},
  year      = {2000},
  doi       = {10.1145/342009.335388}
}

@article{cortes2012,
  author  = {Cortes, Corinna and Mohri, Mehryar and Rostamizadeh, Afshin},
  title   = {Algorithms for Learning Kernels Based on Centered Alignment},
  journal = {Journal of Machine Learning Research},
  volume  = {13},
  pages   = {795--828},
  year    = {2012}
}

@article{holm1979,
  author  = {Holm, Sture},
  title   = {A Simple Sequentially Rejective Multiple Test Procedure},
  journal = {Scandinavian Journal of Statistics},
  volume  = {6},
  number  = {2},
  pages   = {65--70},
  year    = {1979}
}

@article{moody2001,
  author  = {Moody, George B. and Mark, Roger G.},
  title   = {The impact of the {MIT-BIH} Arrhythmia Database},
  journal = {IEEE Engineering in Medicine and Biology Magazine},
  volume  = {20},
  number  = {3},
  pages   = {45--50},
  year    = {2001}
}

@book{efron1993,
  author    = {Efron, Bradley and Tibshirani, Robert J.},
  title     = {An Introduction to the Bootstrap},
  publisher = {Chapman \& Hall},
  address   = {New York},
  year      = {1993}
}

@article{kritopoulos2026,
  author  = {Kritopoulos, Georgios and Neofotistos, Georgios and Barmparis, Georgios D. and Tsironis, Giorgos P.},
  title   = {Addressing Class Imbalance in {ECG} Arrhythmia Classification Using Latent Diffusion and Quantum-Enhanced Generative Modeling},
  journal = {AI in Medicine},
  volume  = {1},
  number  = {3},
  pages   = {23},
  year    = {2026},
  doi     = {10.3390/aimed1030023}
}

@book{tsironis2025,
  author    = {Tsironis, Giorgos},
  title     = {Artificial Intelligence and Complex Dynamical Systems},
  series    = {Understanding Complex Systems},
  publisher = {Springer Nature Switzerland},
  address   = {Cham},
  year      = {2025},
  isbn      = {978-3-031-81945-2},
  doi       = {10.1007/978-3-031-81946-9}
}

@article{almazova2021,
  author  = {Almazova, N. and Barmparis, G. D. and Tsironis, G. P.},
  title   = {Analysis of chaotic dynamical systems with autoencoders},
  journal = {Chaos},
  volume  = {31},
  number  = {10},
  pages   = {103109},
  year    = {2021},
  doi     = {10.1063/5.0055673}
}

@article{chalkiadakis2023,
  author  = {Chalkiadakis, A. and Theocharakis, M. and Barmparis, G. D. and Tsironis, G. P.},
  title   = {Quantum neural networks for the discovery and implementation of quantum error-correcting codes},
  journal = {Chaos},
  volume  = {33},
  number  = {11},
  pages   = {113127},
  year    = {2023},
  doi     = {10.1063/5.0157940}
}

@article{andronis2023,
  author  = {Andronis, I. and Arapantonis, G. and Barmparis, G. D. and Tsironis, G. P.},
  title   = {Quantum targeted energy transfer through machine learning tools},
  journal = {Physical Review E},
  volume  = {107},
  number  = {6},
  pages   = {065301},
  year    = {2023},
  doi     = {10.1103/PhysRevE.107.065301}
}

@article{angelaki2021,
  author  = {Angelaki, Eleni and Marketou, Maria E. and Barmparis, Georgios D. and Patrianakos, Alexandros and Vardas, Panos E. and Parthenakis, Fragiskos and Tsironis, Giorgos P.},
  title   = {Detection of abnormal left ventricular geometry in patients without cardiovascular disease through machine learning: An {ECG}-based approach},
  journal = {The Journal of Clinical Hypertension},
  volume  = {23},
  number  = {5},
  pages   = {935--945},
  year    = {2021},
  doi     = {10.1111/jch.14200}
}

@article{tampakaki2026,
  author  = {Tampakaki, Antonia E. and Barmparis, Georgios D. and Angelaki, Eleni and Marketou, Maria E. and Tsironis, Giorgos P.},
  title   = {Fidelity-Derived Quantum Dissimilarity-Enhanced \$k\$-Nearest Neighbor Algorithm for Arterial Hypertension Detection},
  journal = {AI in Medicine},
  volume  = {1},
  number  = {4},
  pages   = {26},
  year    = {2026},
  doi     = {10.3390/aimed1040026}
}

@article{angelaki2024,
  author  = {Angelaki, E. and Lazarides, N. and Barmparis, G. D. and Kourakis, Ioannis and Marketou, Maria E. and Tsironis, G. P.},
  title   = {T-wave inversion through inhomogeneous voltage diffusion within the {FK3V} cardiac model},
  journal = {Chaos},
  volume  = {34},
  number  = {4},
  pages   = {043140},
  year    = {2024},
  doi     = {10.1063/5.0187655}
}

@article{angelaki2025,
  author  = {Angelaki, Eleni and Barmparis, Georgios D. and Fragkiadakis, Konstantinos and Maragkoudakis, Spyros and Zacharis, Evangelos and Plevritaki, Anthi and Kampanieris, Emmanouil and Kalomoirakis, Petros and Kassotakis, Spyros and Kochiadakis, George and Tsironis, Giorgos P. and Marketou, Maria E.},
  title   = {Diagnostic performance of single-lead electrocardiograms for arterial hypertension diagnosis: a machine learning approach},
  journal = {Journal of Human Hypertension},
  volume  = {39},
  number  = {1},
  pages   = {58--65},
  year    = {2025},
  doi     = {10.1038/s41371-024-00969-4}
}

@misc{belis2023code,
  author       = {Belis, Vasilis and Puljak, Ema and Wo{\'z}niak, Kinga Anna},
  title        = {latent-ad-qml},
  year         = {2023},
  howpublished = {Zenodo software},
  note         = {Version v1.0.4},
  doi          = {10.5281/zenodo.7696203}
}

@misc{qiskit2024,
  author        = {Javadi-Abhari, Ali and Treinish, Matthew and Krsulich, Kevin and Wood, Christopher J. and Lishman, Jake and Gacon, Julien and Martiel, Simon and Nation, Paul D. and Bishop, Lev S. and Cross, Andrew W. and Johnson, Blake R. and Gambetta, Jay M.},
  title         = {Quantum computing with {Qiskit}},
  year          = {2024},
  eprint        = {2405.08810},
  archivePrefix = {arXiv},
  primaryClass  = {quant-ph},
  note          = {Software version 2.4.1 used}
}

@misc{qiskitml2024,
  author        = {Sahin, M. Emre and Altamura, Edoardo and Wallis, Oscar and Wood, Stephen P. and Dekusar, Anton and Millar, Declan A. and Imamichi, Takashi and Matsuo, Atsushi and Mensa, Stefano},
  title         = {Qiskit Machine Learning: an open-source library for quantum machine learning tasks at scale on quantum hardware and classical simulators},
  year          = {2025},
  eprint        = {2505.17756},
  archivePrefix = {arXiv},
  primaryClass  = {quant-ph},
  note          = {Software version 0.9.0 used}
}

\end{document}